\PassOptionsToPackage{noend}{algorithm2e}
\documentclass{l4dc2027}

\usepackage{times}
\usepackage{booktabs}
\usepackage{placeins}
\usepackage[normalem]{ulem}

\RestyleAlgo{ruled}        
\SetAlgoVlined             
\SetAlgoNoEnd              
\DontPrintSemicolon
\SetAlFnt{\small}
\SetAlCapFnt{\small}
\SetAlCapNameFnt{\small}
\SetInd{0.4em}{0.8em}

\title[Spatial and Temporal Robustness]{Bi-level Trajectory Optimization and Robustness Evaluation}

\author{%
  \Name{Ying Zhang} \Email{zying@stu.pku.edu.cn}\\
  \addr School of Advanced Manufacturing and Robotics,
  Peking University, Beijing, China
  \AND
  \Name{An T. Le} \Email{an@robot-learning.de}\\
  \addr College of Engineering and Computer Sciences,
  VinUniversity, Hanoi, Vietnam\\
  Intelligent Autonomous Systems, TU Darmstadt, Darmstadt, Germany
  \AND
  \Name{Lars Lindemann}
  \Email{llindemann@control.ee.ethz.ch}\\
  \addr Automatic Control Laboratory,
  ETH Zurich, Zurich, Switzerland
  \AND
  \Name{Meng Guo} \Email{meng.guo@pku.edu.cn}\\
  \addr School of Advanced Manufacturing and Robotics,
  Peking University, Beijing, China%
}

\begin{document}

\maketitle

\begin{abstract}%
Trajectory planning in adversarial environments must account for how other
robots choose to respond. Response opportunities depend on prior actions
and can change during execution. However, existing methods often neglect
dependencies between responses by aggregating changes as a cost, or
assume exact execution of the derived trajectory. This paper
formulates a bi-level problem in which a robot selects a feasible timed
trajectory to minimize the cumulative effectiveness of optimal response
schedules. The proposed method embeds response optimization in a batched
search over sparse trajectory guides. It finds contact intervals between
support points and uses dynamic programming to optimize responses across
the full trajectory, allowing many guides to be scored in parallel. The
same evaluator reoptimizes responses under expanded detection regions,
while an early-passage penalty accounts for execution lag.
The resulting score guides the search and the selection of smoothed
and retimed trajectories.
The batched method takes 55\% less time than the fastest baseline.
Across 30 environments, spatial and temporal margins reduce closed-loop response
effectiveness by up to 16.49\% on average and 31.83\% in the worst 20\% of runs.
\end{abstract}


\section{Introduction}
\label{sec:introduction}

\begin{figure}[htbp]
  \centering
  \includegraphics[width=0.95\linewidth]{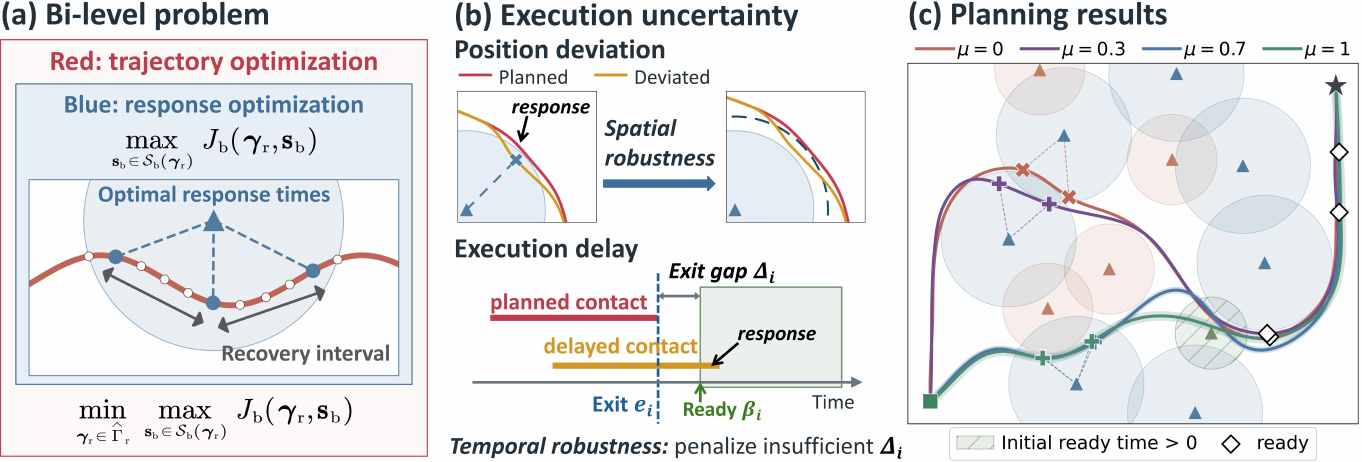}
  \vspace{-0.1in}
  \caption{
\textbf{(a)} The red robot plans a trajectory to minimize the effectiveness of optimal
blue responses;
\textbf{(b)} Position errors and delays during execution can change the response and effectiveness drastically;
\textbf{(c)} $4$ candidate trajectories illustrate the trade-offs between
nominal effectiveness and robustness.}
  \label{fig:intro-response-robustness}
  \vspace{-0.2in}
\end{figure}

Robot motion planning becomes a strategic problem when other robots can
adapt their responses; treating their behavior as fixed can overlook these
interactions~\citep{burger2022interaction}. Consider testing a robotic
monitoring system illustrated in
Fig.~\ref{fig:intro-response-robustness}:
a mobile robot as the red side must reach a
destination while minimizing the measurements collected by stationary sensing
robots as the blue side. Each sensing robot can respond only within
its sensing range and at or after its initial readiness time, with a recovery interval between
responses. The red side seeks a feasible route and timing that minimize
the effectiveness of accumulative best responses from the blue side.

Recovery constraints make routing depend on previous encounters, as
recognized in planning with recovering hazards~\citep{kaczmarczyk2026hostile}.
Each responder chooses when to act: an early response can exclude
a more effective later one. Execution uncertainty adds a second difficulty:
spatial and timing deviations can alter interactions between
robots~\citep{rodionova2023temporal,schon2026spatiotemporal}.
A position deviation can create contact, while a
delay can postpone the exit until after a blue robot becomes ready,
as shown in
Fig.~\ref{fig:intro-response-robustness}. The blue side can then change its
schedule and sharply increase response effectiveness. Spatial and temporal
robustness analyses must therefore assess changes in the optimal response
under execution errors.

\subsection{Related Work}

\noindent\textbf{Routing with spatial and temporal costs.}
Risk-aware routing minimizes accumulated exposure or detection costs
\citep{zabarankin2006aircraft,royset2009routing}.
Time-dependent shortest paths and safe-interval planning account for
changing travel costs and temporal motion feasibility
\citep{orda1990time,phillips2011sipp,he2021waiting}.
These approaches provide tools for reasoning about where and when to move.
However, accumulated costs or prescribed availability intervals do not by
themselves represent a responder that chooses its actions and whose later
availability depends on its earlier responses.

\noindent\textbf{Strategic motion planning.}
Game-theoretic motion planning represents opposing objectives through
reach-avoid and dynamic games~\citep{zhou2018reachavoid,banik2022attack}.
Stackelberg formulations embed the follower's optimal decisions in the
planner's optimization~\citep{burger2022interaction}.
Recovery periods have also been modeled on graphs where hazards act
automatically on contact~\citep{kaczmarczyk2026hostile}.
However, these formulations do not directly capture the choice of how
many responses to make and when to make them across separate visits along
a continuous timed trajectory. Recovery links these decisions across
visits, so deferring an eligible response can preserve a more effective
one later.

\noindent\textbf{Batched trajectory optimization.}
GPUs accelerate trajectory optimization by evaluating sampled trajectories
in parallel for model predictive control~\citep{bhardwaj2022storm} or by
refining multiple initial guesses concurrently for collision-free motion
generation~\citep{sundaralingam2023curobo}. GATO parallelizes constrained
trajectory optimization both within and across solves~\citep{du2026gato}.
Motion Planning via Optimal Transport (MPOT) batches directional cost probes
and applies Sinkhorn updates without requiring objective
gradients~\citep{le2023accelerating}.
Nonetheless, these methods leave open how to score each candidate against
an optimal response schedule under recovery constraints. This requires
recovering contact intervals between support points and optimizing
responses across visits. Smoothing and retiming can change both contact
intervals and admissible response times, so the resulting trajectories
must be reevaluated.

\noindent\textbf{Spatial and temporal robustness.}
Robustness semantics for temporal logic quantify spatial margins to
specification violation~\citep{fainekos2009robustness,donze2010robust,
lindemann2019robust}, while temporal and joint spatiotemporal semantics
characterize tolerance to timing and combined
perturbations~\citep{rodionova2023temporal,schon2026spatiotemporal}.
However, a margin to specification violation does not directly quantify
the change in optimal cumulative response effectiveness. Spatial
deviations and timing delays can change which responses are feasible
under the recovery constraints and which schedule is optimal.
Assessing this sensitivity therefore requires reoptimizing the blue-side
response schedule for each evaluated perturbation.

\subsection{Our Method}

The proposed framework combines sparse trajectory search with batched
evaluation of blue-side responses and execution robustness. For each timed
polyline guide, analytic intersections recover contact intervals between
support points, and dynamic programming optimizes response times subject
to recovery constraints across visits. The same evaluator quantifies
increases in optimal response effectiveness {under the expanded
detection regions. An early-passage penalty evaluates execution lag
via the same contacts.} The nominal response cost and robustness
penalties guide a polytope search adapted from our earlier work~MPOT.
Each iteration scores directional probes across multiple guides in parallel,
with response evaluations also batched across robots. This parallelism
supports fast evaluation and guide updates despite the repeated response
optimizations required for robustness assessment. Retained guides are
fitted with cubic splines at multiple smoothing levels and retimed under
the motion constraints. The resulting trajectories are reevaluated before
reference selection because smoothing and retiming can change contact
intervals and admissible response times. The user specifies the spatial
and temporal margin fractions, and the planner selects the feasible
candidate with the lowest task overall cost for that setting.

The contributions are: (I) \textbf{an efficient bi-level trajectory planner},
which evaluates sparse
guides in parallel and provides a reusable evaluator for comparing
trajectories from different
planners under the same recovery constraints;
and (II) \textbf{the spatial and temporal robustness
measures for adversarial scenarios}, which distinguish trajectories with
similar nominal costs by quantifying how much
optimal response effectiveness fluctuates under execution uncertainties
and delays.

\section{Problem Formulation}
\label{sec:problem-formulation}

\subsection{Red-side Kinematics and Constraints}
\label{subsec:trajectory-model}

Consider a red-side robot moving from a given initial
position~$\mathbf{x}_{\texttt{S}}$ to a goal position~$\mathbf{x}_{\texttt{G}}$
in a planar region~$\mathcal{X}\subset\mathbb{R}^2$.
Its trajectory~$\boldsymbol{\gamma}_\texttt{r}:[0,T]\rightarrow\mathcal{X}$,
heading~$\theta$, and speed~$v$ satisfy the following:
\begin{equation}
    \dot{\boldsymbol{\gamma}}_\texttt{r}(t)
    =v(t)[\cos\theta(t),\, \sin\theta(t)]^{\top},\quad
    \dot{\theta}(t)=\omega(t),\quad
    \dot{v}(t)=u(t);
  \label{eq:nominal-trajectory}
\end{equation}
where~$u$ and~$\omega$ denote the tangential acceleration and angular
velocity inputs, respectively, and~$T>0$ is a finite trajectory duration
selected by the planner. The states are absolutely continuous, and
the dynamics hold almost everywhere.
The terminal conditions are $\boldsymbol{\gamma}_\texttt{r}(0)
    =\mathbf{x}_{\texttt{S}}$ and $\boldsymbol{\gamma}_\texttt{r}(T)
    =\mathbf{x}_{\texttt{G}}$.
Moreover, the motion constraints are given by:
\begin{equation}
  0\leq v(t)\leq v_{\texttt{max}},\quad
  -a_-\leq u(t)\leq a_+,\quad
  |v(t)\omega(t)|\leq a_{\texttt{lat}},
  \quad t\in[0,\, T];
  \label{eq:kinematic-constraints}
\end{equation}
where~$v_{\texttt{max}}>0$ is the speed limit, $a_+,a_->0$
are the acceleration and deceleration limits, respectively,
and~$a_{\texttt{lat}}>0$ is the lateral acceleration limit.
Define~$\widehat{\Gamma}_\texttt{r}$ as the set of
trajectories~$\boldsymbol{\gamma}_\texttt{r}$ admitting the duration~$T$
with the states and inputs satisfying the endpoint conditions and
\eqref{eq:nominal-trajectory}--\eqref{eq:kinematic-constraints}.

\subsection{Blue-side Model and Strategy}
\label{subsec:interaction-model}
Consider a team of stationary blue-side
robots~$\mathcal{B}\triangleq\{1,\cdots,N_\texttt{b}\}$.
Each blue robot~$i\in \mathcal{B}$ locates at position~$\mathbf{c}_i$
with detection radius~$R_i>0$ and recovery interval~$\tau_i>0$.
Its detection region is~$\mathcal{D}_i\triangleq\{\mathbf{x}\in\mathcal{X}:
\|\mathbf{x}-\mathbf{c}_i\|_2\leq R_i\}$. Given~$\boldsymbol{\gamma}_\texttt{r}
\in\widehat{\Gamma}_\texttt{r}$, its occupancy set is
$\mathcal{T}_i(\boldsymbol{\gamma}_\texttt{r})\triangleq\{t\in[0,T]:
\boldsymbol{\gamma}_\texttt{r}(t)\in\mathcal{D}_i\}$.
Robot~$i$ first becomes ready at time~$\beta_i\geq0$.
A response schedule~$\mathbf{s}_i\triangleq(t_{i,1},\cdots,t_{i,n_i})$
with~$n_i\geq0$ is admissible if and only if every~$t_{i,k}$ belongs to
$\mathcal{T}_i(\boldsymbol{\gamma}_\texttt{r})\cap[\beta_i,\infty)$ and every consecutive
pair satisfies~$t_{i,k+1}-t_{i,k}\geq\tau_i$, including across separate visits.
The set~$\mathcal{S}_i(\boldsymbol{\gamma}_\texttt{r})$ includes all such
schedules.
For~$t\in\mathcal{T}_i(\boldsymbol{\gamma}_\texttt{r})$,
the response effectiveness of robot~$i$ is given by
$q_i(t,\boldsymbol{\gamma}_\texttt{r})\triangleq
\rho_i(\|\boldsymbol{\gamma}_\texttt{r}(t)-\mathbf{c}_i\|_2)$,
where~$\rho_i:[0,R_i]\rightarrow\mathbb{R}_{\geq0}$ is continuous and
nonincreasing. With full preview of~$\boldsymbol{\gamma}_\texttt{r}$,
robot~$i$ chooses an admissible schedule to maximize its cumulative
effectiveness~$J_i(\boldsymbol{\gamma}_\texttt{r},\mathbf{s}_i)
\triangleq\sum_{k=1}^{n_i}q_i(t_{i,k},\boldsymbol{\gamma}_\texttt{r})$.
Consequently, the whole team~$\mathcal{B}$ selects the joint schedule~$\mathbf{s}_\texttt{b}\triangleq(\mathbf{s}_i)_{i\in\mathcal{B}}$
from~$\mathcal{S}_\texttt{b}(\boldsymbol{\gamma}_\texttt{r})\triangleq
\prod_{i\in\mathcal{B}}\mathcal{S}_i(\boldsymbol{\gamma}_\texttt{r})$
to maximize the total cumulative effectiveness:
\begin{equation}
  J_\texttt{b}(\boldsymbol{\gamma}_\texttt{r},\, \mathbf{s}_\texttt{b})
  \triangleq
  \sum_{i\in\mathcal{B}}J_i(\boldsymbol{\gamma}_\texttt{r},\, \mathbf{s}_i),
  \label{eq:blue-response-objective}
\end{equation}
where the local schedule~$\mathbf{s}_i$ is independent across robots and simultaneous responses are allowed.

\subsection{Overall Bi-level Optimization Problem}
\label{subsec:bilevel-objective}

The red-side robot selects a feasible trajectory~$\boldsymbol{\gamma}_\texttt{r}
\in\widehat{\Gamma}_\texttt{r}$ to minimize
the cumulative effectiveness~$J_\texttt{b}$ of the optimal joint blue-side
response~$\mathbf{s}_\texttt{b}\in
  \mathcal{S}_\texttt{b}(\boldsymbol{\gamma}_\texttt{r})$, i.e.,
\begin{equation}
  \min_{\boldsymbol{\gamma}_\texttt{r}
  \in\widehat{\Gamma}_\texttt{r}}
  \quad
  \max_{\mathbf{s}_\texttt{b}\in
  \mathcal{S}_\texttt{b}(\boldsymbol{\gamma}_\texttt{r})}
  J_\texttt{b}(\boldsymbol{\gamma}_\texttt{r},
  \mathbf{s}_\texttt{b}),
  \label{eq:bilevel-trajectory-problem}
\end{equation}
which results in a bi-level min--max formulation of a zero-sum
Stackelberg game, with the leader--follower structure used in
game-theoretic motion planning~\citep{burger2022interaction,zhao2025interactive}.

The above problem is \emph{challenging} due to two aspects:
(I) For a fixed trajectory, each blue-side robot chooses how many times
to respond and when, within the possibly disconnected set
$\mathcal{T}_i\cap[\beta_i,\infty)$. These schedule choices preclude direct use of
the KKT reformulation of the convexified follower problem
in~\citet{burger2022interaction} or the convex follower model
in~\citet{zhao2025interactive}. In the graph-based recovery model
of~\citet{kaczmarczyk2026hostile}, hazards act automatically on contact,
so they cannot skip an eligible response to preserve a later one;
(II) A small change in geometry or timing can move a contact before~$\beta_i$
or bring two response opportunities less than~$\tau_i$ apart. The
optimal response value can then jump, limiting the direct use of functional
gradients and local convex approximations from~\citet{chomp2013,schulman2014trajopt}.

\section{Proposed Solution}
\label{sec:proposed-solution}

\begin{figure}[t!]
  \centering
  \includegraphics[width=0.95\linewidth]{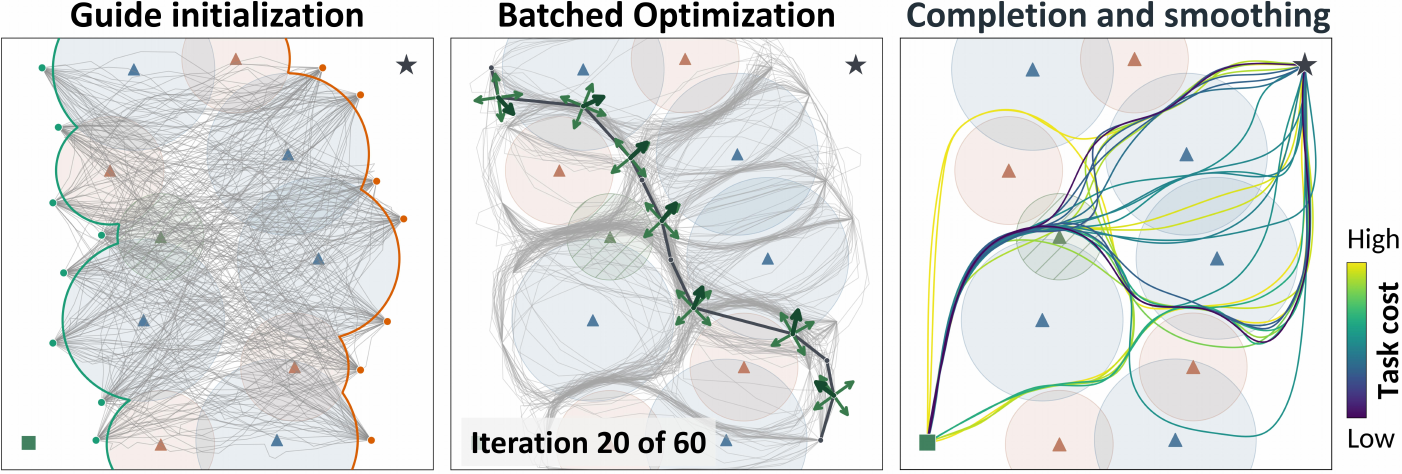}
  \vspace{-0.1in}
  \caption{
\textbf{Left}: Sampled entry and exit points define the sparse polyline guides;
\textbf{Middle}: Batched optimization scores the guide perturbations in parallel,
using dynamic programming to account for
recovery constraints in the response scheduling;
\textbf{Right}: Selected guides are connected to the start and goal, smoothed and
re-timed. The resulting feasible trajectories are colored by task cost
as a combination of effectiveness and robustness.}
  \label{fig:alg}
  \vspace{-0.2in}
\end{figure}

The proposed method constructs a feasible reference trajectory that limits
blue-side response effectiveness under spatial deviations and execution
lag, as summarized in Fig.~\ref{fig:alg}.
In Sec.~\ref{subsec:polyline-optimization}, intersections between
guide segments and detection disks identify contact intervals. Dynamic
programming then evaluates response schedules while accounting for recovery
across visits. The spatial and temporal robustness evaluation in
Sec.~\ref{subsec:robustness-evaluation} {characterizes
  how the expanded detection regions with a temporal penalty might
  change the blue-side response and the effectiveness.}
This score guides the batched polytope search in Sec.~\ref{subsec:overall-framework}
via GPU acceleration.
{The retained guides
are smoothed with multiple parameter settings and retimed to satisfy the
motion constraints.}
The feasible trajectories are then rescored to select the final reference.

\subsection{Blue-side Response Evaluation for Timed Polylines}
\label{subsec:polyline-optimization}

This subsection approximates the inner maximization
in~\eqref{eq:bilevel-trajectory-problem} for a given red-side guide.
Contact intervals along the timed polyline guide are sampled at or after each
robot's initial readiness time, and dynamic programming optimizes the response
schedule subject to recovery intervals.

\noindent\textbf{Timed Polyline Representation.}
The red-side guide~$\mathbf{P}\triangleq(\mathbf{p}_0,\cdots,\mathbf{p}_N)$ is a
polyline with fixed endpoints and guide points. A complete
guide connects~$\mathbf{x}_{\texttt{S}}$ to~$\mathbf{x}_{\texttt{G}}$.
To assign times along the polyline, each nonzero segment is traversed
at~$v_{\texttt{max}}$ from~\eqref{eq:kinematic-constraints},
yielding the arrival times
$t_{j+1}\triangleq t_j+\|\mathbf{p}_{j+1}-\mathbf{p}_j\|_2/v_{\texttt{max}}$.
The arrival times are measured from~$t_0=0$.
Moreover, linear interpolation through the guide points~$\mathbf{p}_j$ at their
arrival times~$t_j$ yields the denser timed
polyline~$\boldsymbol{\gamma}_{\texttt{r}}$.

\noindent\textbf{Contact Intervals and Candidate Times.}
Given the timed waypoints in~$\boldsymbol{\gamma}_{\texttt{r}}$,
each segment is intersected with the detection region~$\mathcal{D}_i$
of blue-side robot~$i\in\mathcal{B}$. Linear interpolation of the
waypoint times maps each intersection to a contact interval.
Merging overlapping intervals gives an interval
representation of the
occupancy set~$\mathcal{T}_i(\boldsymbol{\gamma}_{\texttt{r}})$
as defined in Sec.~\ref{subsec:interaction-model}.
Each interval is restricted to times~$t\geq \beta_i$
and sampled with spacing at most~$\delta>0$,
retaining endpoints and singleton contacts. The output
for robot~$i$ is the candidate set of response time instances
$\widehat{\mathcal{T}}_i\triangleq
\{\widehat{t}_{i,k}\}_{k=0}^{K_i-1}
\subseteq\mathcal{T}_i(\boldsymbol{\gamma}_{\texttt{r}})\cap[\beta_i,\infty)$,
containing~$K_i$ distinct time instances indexed in increasing order.
When no eligible contact occurs, $\widehat{\mathcal{T}}_i=\varnothing$
and~$K_i=0$.

\noindent\textbf{Response Schedule Optimization.}
The objective for blue-side robot~$i\in \mathcal{B}$ is to maximize~$J_i$
over schedules~$\mathbf{s}_i\in
\mathcal{S}_i(\boldsymbol{\gamma}_{\texttt{r}})$ whose response time instances
belong to its candidate set~$\widehat{\mathcal{T}}_i$.
The product structure of~$\mathcal{S}_{\texttt{b}}$ and the additive
objective in~\eqref{eq:blue-response-objective} allow one dynamic
program per robot.
For robot~$i$, the ordered candidates determine the recovery index
$k^+\triangleq\min\{j:k<j<K_i,\,
\widehat{t}_{i,j}\geq\widehat{t}_{i,k}+\tau_i\}$ when such an index
exists, and~$k^+=K_i$ otherwise. This index identifies the next eligible
instance after a response at~$\widehat{t}_{i,k}$ and can lie in a later
detection. Let~$V_{i,k}$ denote the maximum effectiveness obtainable from
instance~$k$ onward when robot~$i$ is ready.
The choice to skip or respond gives the backward
recurrence from~\citet[Chap.~6]{kleinberg2006algorithm}
\begin{equation}
 V_{i,k}=\max\!\big\{V_{i,k+1},\,
 q_i(\widehat{t}_{i,k},\, \boldsymbol{\gamma}_{\texttt{r}})+V_{i,k^+}\big\},
 \qquad V_{i,K_i}=0;
 \label{eq:blue-response-dp}
\end{equation}
where the first term skips instance~$k$ and the second adds its response
effectiveness before resuming at~$k^+$.
Evaluating~\eqref{eq:blue-response-dp} backward gives the optimal value~$V_{i,0}$,
where~$V_{i,0}=0$ holds when~$K_i=0$.

The maximization above recover a
schedule~$\widehat{\mathbf{s}}_i\in
\mathcal{S}_i(\boldsymbol{\gamma}_{\texttt{r}})$ by backtracking
with~$J_i(\boldsymbol{\gamma}_{\texttt{r}},\widehat{\mathbf{s}}_i)=V_{i,0}$.
Combining these schedules yields
$\widehat{\mathbf{s}}_{\texttt{b}}\triangleq
(\widehat{\mathbf{s}}_i)_{i\in\mathcal{B}}$
and the approximated effectiveness
$\widehat{J}_{\texttt{b}}(\boldsymbol{\gamma}_{\texttt{r}})
\triangleq J_{\texttt{b}}(\boldsymbol{\gamma}_{\texttt{r}},
\widehat{\mathbf{s}}_{\texttt{b}})
=\sum_{i\in\mathcal{B}}V_{i,0}$.
Binary search constructs the recovery indices in
$\mathcal{O}(K_i\log(2+K_i))$ time per robot, followed by a linear pass
and backtracking. Such evaluations can be batched across trajectories and
robots.
Note that the joint schedule~$\widehat{\mathbf{s}}_{\texttt{b}}$
maximizes~\eqref{eq:blue-response-objective} over admissible joint schedules
restricted to each robot's candidate response times. Since every such schedule
is also feasible in continuous time, the resulting effectiveness
$\widehat{J}_{\texttt{b}}(\boldsymbol{\gamma}_{\texttt{r}})$ is a lower bound
on the continuous inner maximum in~\eqref{eq:bilevel-trajectory-problem}
for the same timed polyline~$\boldsymbol{\gamma}_{\texttt{r}}$.

\subsection{Spatial and Temporal Robustness Evaluation}
\label{subsec:robustness-evaluation}

Given a timed polyline trajectory~$\boldsymbol{\gamma}_{\texttt{r}}$
and the response evaluator from Sec.~\ref{subsec:polyline-optimization},
this part accounts for the spatial deviations and temporal delays
during execution that might change the actual effectiveness.
{The spatial evaluation computes the response effectiveness under
expanded detection regions, and the temporal evaluation penalizes the exits
shortly before robots' initial readiness times. These terms form the overall
augmented cost for the given trajectory~$\boldsymbol{\gamma}_{\texttt{r}}$.}

\noindent\textbf{Spatial Robustness Evaluation.}
Let~$\delta_{\texttt{s}}\geq0$ be the desired spatial margin.
Given the timed trajectory~$\boldsymbol{\gamma}_{\texttt{r}}$,
{a prescribed fraction~$\mu_{\texttt{s}}\in[0,1]$ of
  this margin is applied to expand each detection
  radius~$R_i+\mu_{\texttt{s}}\delta_{\texttt{s}}$
  for each blue-side robot~$i\in\mathcal{B}$.}
Segment intersections then yield the expanded occupancy sets,
thus extending the current contact intervals or introducing new ones.
At each contact time~$t$, the response effectiveness is adjusted to
$\rho_i(\max\{\|\boldsymbol{\gamma}_{\texttt{r}}(t)-\mathbf{c}_i\|_2
-\mu_{\texttt{s}}\delta_{\texttt{s}},0\})$.
Applying~\eqref{eq:blue-response-dp} to the resulting contacts with
these adjusted values yields the \emph{updated response schedule}
and the cumulative effectiveness~$\overline{J}_{\texttt{b}}^\delta$
under the prescribed spatial margin.

\noindent\textbf{Temporal Robustness Evaluation.}
{Let~$\eta(\cdot)$ be the nonnegative margin for the delay that
might occur during execution, which can be
calibrated from historical data.}
Let~$e_i$ be the last expanded contact time of robot~$i$ before
restricting contacts to~$t\geq \beta_i$. Then, the margin~$\Delta_i\triangleq \beta_i-e_i$ measures the time
between this exit and the initial readiness time~$\beta_i$.
Similar to the spatial case, {a prescribed fraction~$\mu_{\texttt{t}}\in[0,1]$
is applied to the delay margin~$\eta_i\triangleq\mu_{\texttt{t}}\eta(e_i)$.}
To penalize exits shortly before readiness,
a penalty~$\overline{J}_i^\tau\triangleq\rho_i(R_i)(1-\Delta_i/\eta_i)^2$
is applied for~$0<\Delta_i<\eta_i$ and zero otherwise.
Summing these penalties
yields~$\overline{J}_{\texttt{b}}^\tau(\boldsymbol{\gamma}_{\texttt{r}})$.

\noindent\textbf{Task Overall Cost.}
For the prescribed robustness fractions, the task overall cost
combines the response value and temporal penalty on the expanded geometry:
\begin{equation}
 J_{\texttt{b}}(\boldsymbol{\gamma}_{\texttt{r}})
 \triangleq\overline{J}_{\texttt{b}}^\delta(\boldsymbol{\gamma}_{\texttt{r}})
 +\overline{J}_{\texttt{b}}^\tau(\boldsymbol{\gamma}_{\texttt{r}}),
 \label{eq:robust-task-cost}
\end{equation}
where both terms account for the same
updated response schedule under the spatial deviations and execution delay.
{Note that the setting~$\mu_{\texttt{s}},\mu_{\texttt{t}}$ to zero recovers the nominal
objective~$\widehat{J}_{\texttt{b}}$, while setting both to one
yields maximum uncertainty.}
{Thus, the red-side planner can minimize this cost to limit the fluctuation
of effectiveness under the prescribed spatial deviations and execution delay.}

\subsection{Batched Optimization and Smoothing}
\label{subsec:overall-framework}

This subsection searches for a reference
trajectory~$\boldsymbol{\gamma}_{\texttt{r}}$ that minimizes blue-side response
effectiveness while increasing spatial and temporal robustness.
Batched search first optimizes sparse polyline guides according to the task
overall cost~$J_{\texttt{b}}(\boldsymbol{\gamma}_{\texttt{r}})$.
The retained guides are then smoothed with cubic splines and retimed
to satisfy the motion constraints.
Finally, the feasible candidates are reevaluated, and the trajectory
with the lowest task overall cost is selected as the reference.

\noindent\textbf{Batched Optimization.}
The batched optimizer for the red-side polylines
adapts the polytope search from
our earlier work MPOT~\citep{le2023accelerating}.
Multiple guides are initialized to explore alternative passages
through the detection regions.
Let~$\mathcal{D}\triangleq\bigcup_{i\in\mathcal{B}}\mathcal{D}_i$ be
the union of blue-side detection regions.
Assume that the start~$\mathbf{x}_{\texttt{S}}$ and
goal~$\mathbf{x}_{\texttt{G}}$ lie outside~$\mathcal{D}$.
If they belong to the same connected component of
$\mathcal{X}\setminus\mathcal{D}$, a guide is initialized within it.
Otherwise, entry and exit points are sampled uniformly along
$\partial\mathcal{D}$ bordering the start and goal components, and
middle guides are sampled from a Gaussian process conditioned
on each entry--exit pair.
An A$^\star$ connection from~$\mathbf{x}_{\texttt{S}}$ to each entry
point is cached, and its travel time offsets arrival times
on the middle guide.

Let~$L$ denote the number of initialized guides, each containing
$N+1$ points, and collect them at iteration~$k$ as
$\widehat{\mathbf{P}}^k\triangleq
(\mathbf{P}_1^k,\cdots,\mathbf{P}_L^k)
\in\mathbb{R}^{L\times(N+1)\times2}$.
Each guide~$\mathbf{P}$ is timed as in
Sec.~\ref{subsec:polyline-optimization} to obtain the timed
polyline~$\boldsymbol{\gamma}_{\texttt{r}}$, with the search cost
$c(\mathbf{P})\triangleq
J_{\texttt{b}}(\boldsymbol{\gamma}_{\texttt{r}})
+\lambda_{\texttt{tr}} c_{\texttt{tr}}(\mathbf{P})$, where~$\lambda_{\texttt{tr}}\geq0$ and
$c_{\texttt{tr}}(\mathbf{P})\triangleq
\sum_{j=1}^{N-1}(1-\cos\phi_j)$ penalizes the turning angle~$\phi_j$
between consecutive nonzero segments.
The~$H\triangleq L(N-1)$ internal points are indexed by
$h\in\{1,\cdots,H\}$.
Each~$\mathbf{p}_h^k\in\mathbb{R}^2$ is probed
along~$M$ unit directions~$\mathbf{d}_{hm}^k\in\mathbb{R}^2$ of a randomly
rotated regular polygon, where~$m\in\{1,\cdots,M\}$.
Replacing~$\mathbf{p}_h^k$ with
$\mathbf{p}_h^k+\varrho_k\mathbf{d}_{hm}^k$ gives the scalar probe
cost~$C_{hm}^k\in\mathbb{R}$ after recomputing the arrival times and
response schedules.
The resulting update of each free support point~$\mathbf{p}_h^k$,
based on the normalized directional weights, is given as follows:
\begin{equation}
 w_{hm}^k
 \triangleq
 \frac{\textsf{exp}(-C_{hm}^k/\varepsilon_{\texttt{w}})}
 {\sum_{q=1}^{M}
 \textsf{exp}(-C_{hq}^k/\varepsilon_{\texttt{w}})},\quad
 \mathbf{p}_h^{k+1}
 \triangleq\mathbf{p}_h^k+
 \alpha_k\varrho_k\sum_{m=1}^{M}
 w_{hm}^k\mathbf{d}_{hm}^k;
 \label{eq:mpot-update}
\end{equation}
where~$w_{hm}^k\in(0,1)$ are scalar weights satisfying
$\sum_{m=1}^{M}w_{hm}^k=1$, and
$\alpha_k,\varrho_k,\varepsilon_{\texttt{w}}>0$ are design parameters.
{The probe directions follow our earlier MPOT framework and form positive spanning
sets in the direct search, see~\citet{le2023accelerating,audet2006mads}.
However, the weights are computed independently for each point via
softmax instead of Sinkhorn iterations.}
After termination, refined start and goal connectors complete the timed
polylines, whose overall costs are recomputed.
The output is
a set of candidate polylines~$\Gamma_{\texttt{r}}$ with the~$\overline{K}>0$
lowest~$J_{\texttt{b}}(\boldsymbol{\gamma}_{\texttt{r}})$ values.

\noindent\textbf{Smoothing and Re-timing.}
Each timed polyline~$\boldsymbol{\gamma}_{\texttt{r}}$ in~$\Gamma_{\texttt{r}}$
is further re-sampled by arc length and fitted with a
cubic B-spline~$\boldsymbol{\sigma}(\zeta)$ with fixed endpoints
from~\citet[Chap.~3]{piegl1997nurbs}.
Note that~$\zeta\in[0,1]$ is the geometric curve parameter.
The fitting is repeated with several prescribed smoothing factors to
generate multiple candidates with larger values allowing more deviations
from the guide polyline. Only candidates that preserve the endpoints
and stay within the workspace while avoiding self-intersections
proceed to the next stage of re-timing.

Each {retained} spline is re-timed via the forward--backward velocity-profile
algorithm from the work in~\citet{heilmeier2020minimum}
{to impose the constraints in~\eqref{eq:kinematic-constraints}
  at arc-length samples.
Let~$v_j$ denote the speed at sample~$s_j$, with
$\Delta s_j\triangleq s_{j+1}-s_j>0$.}
{The initial speed is set to the maximum feasible value under
the current motion.} The initial heading is aligned with the path
tangent, and the terminal speed is free.
Candidates incompatible with these conditions are discarded.
Under piecewise-constant tangential acceleration, the interval duration
is given by~$\Delta t_j\triangleq2\Delta s_j/(v_j+v_{j+1})$.
Accumulating these durations gives the arrival times at the arc-length
samples. Let~$s(t)$ denote the distance traveled along the spline under
the piecewise-constant acceleration profile, and let~$\ell(\zeta)$ denote
the spline arc length from its start to parameter~$\zeta$.
The timed trajectory is
$\boldsymbol{\gamma}_{\texttt{r}}(t)
\triangleq\boldsymbol{\sigma}(\zeta(t))$,
where~$\zeta(t)\triangleq\ell^{-1}(s(t))$.
The candidates passing the geometric and sampled motion checks form
the \emph{reduced} set of candidate trajectories~$\widetilde{\Gamma}_{\texttt{r}}$,
as illustrated in Fig.~\ref{fig:alg}.

\noindent\textbf{Reference Selection.}
Each~$\boldsymbol{\gamma}_{\texttt{r}}\in \widetilde{\Gamma}_{\texttt{r}}$ is
re-evaluated as smoothing and retiming can change its occupancy
sets, response schedule, and robustness.
Among the generated feasible candidates, the trajectory with
the lowest overall cost~\eqref{eq:robust-task-cost} is selected as
the final reference.
If~$\widetilde{\Gamma}_{\texttt{r}}=\varnothing$, no reference
candidate is returned.
By varying the fractions~$\mu_{\texttt{s}},\mu_{\texttt{t}}$ and re-running the planner,
the user can compare different red-side trajectories obtained
under different spatial and temporal planning margins.
More examples are given in the numerical studies in the sequel.

\begin{figure}[t!]
  \centering
  \includegraphics[width=0.95 \linewidth]{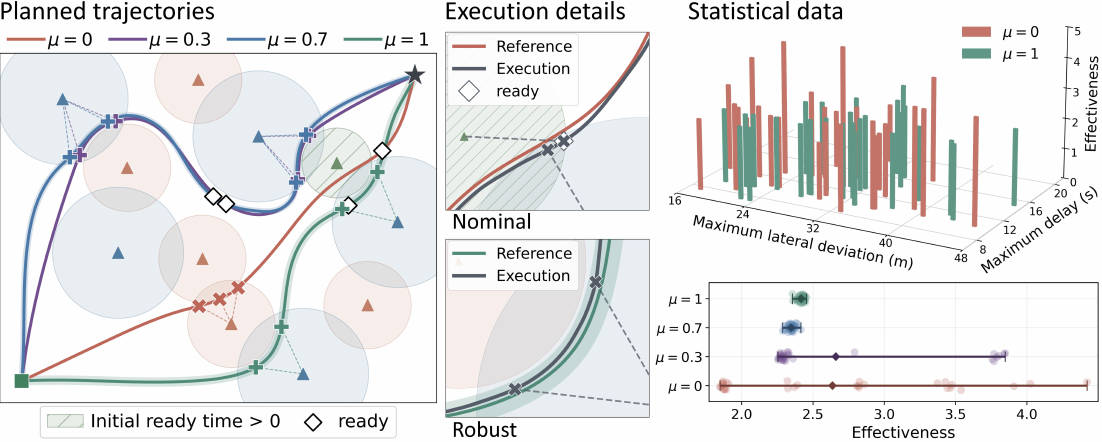}
  \vspace{-0.1in}
  \setlength{\topsep}{0pt}
  \caption{\textbf{Left}: Planned trajectories for $\mu\in\{0,0.3,0.7,1\}$ in one environment.
Crosses mark responses, diamonds mark readiness, and hatching marks the detection
region of an initially unready robot;
\textbf{Middle}: Execution delay creates an additional response opportunity at
$\mu=0$. The trajectory at $\mu=1$ leaves more clearance for tracking errors;
\textbf{Right}: Response effectiveness versus lateral deviation and delay for
$\mu=0$ and $\mu=1$ (\textbf{top}), and samples, means, and ranges for all four settings
(\textbf{bottom}). Both $\mu=0.7$ and $\mu=1$ yield lower means and narrower ranges than
$\mu=0$.}
  \label{fig:experimental-settings}
  \vspace{-0.2in}
\end{figure}

\section{Experiments}
\label{sec:experiments}

For numerical validation, the proposed method is implemented in \texttt{Python3}
using \texttt{PyTorch} for trajectory vectorization and optimization. The experiments
are conducted on a computer with an Intel Core i9-14900KF CPU and an NVIDIA
RTX 4080 GPU.

\subsection{Simulation Setup}
\label{subsec:experimental-settings}

The $5\,\mathrm{km}\times4\,\mathrm{km}$ workspace has start
\mbox{$\mathbf{x}_{\texttt{S}}=[0.2,0.2]^{\top}\,\mathrm{km}$}
and goal \mbox{$\mathbf{x}_{\texttt{G}}=[4.8,3.8]^{\top}\,\mathrm{km}$}.
The motion limits are
$v_{\texttt{max}}=50\,\mathrm{m/s}$,
$a_+=a_-=2\,\mathrm{m/s^2}$, and $a_{\texttt{lat}}=4\,\mathrm{m/s^2}$.
$30$ environments are sampled, $10$ each with $5$, $10$, or $15$ blue robots,
with no detection-free start-to-goal path.
Responses follow $\rho_i(d)=Q_i(1-d/(2R_i))$ within $R_i$,
where $Q_i$ is the center effectiveness.


During simulated execution, planned trajectories are tracked by a
controller with noisy state observations, first-order acceleration lag,
and correlated acceleration disturbances. The control and integration period
is $0.02\,\mathrm{s}$; blue responses are replanned every $1\,\mathrm{s}$.
In $600$ calibration runs separate from evaluation,
spatial deviation is measured from a continuous local projection
onto the reference, and the margin is set to the $95$th percentile
of per-run maxima, $\delta_{\texttt{s}}\approx53.47\,\mathrm{m}$.
The lag margin $\eta(t)\approx\max\{0,\,0.9735+0.08171t\}$
is fitted by least squares to the maximum lag across calibration runs
as a function of reference time $t$, measured in seconds.



\subsection{Planning Results and Ablation Study}
\label{subsec:margin-fraction-experiment}

Four settings $\mu_{\texttt{s}}=\mu_{\texttt{t}}=\mu\in\{0,0.3,0.7,1\}$
compare Nominal at $\mu=0$ with Robust at $\mu>0$.
Each uses five shared planning seeds per environment, with one reference
selected per run as in Sec.~\ref{subsec:overall-framework} and executed
$30$ times under matched disturbances across settings.
Guide search uses at least $300$ initial candidates and at
most $60$ iterations; up to $20$ valid guides with the lowest task costs
are completed and fitted at five smoothing levels.
Typical stage times are approximately $1.71\,\mathrm{s}$ for batched optimization,
$0.32\,\mathrm{s}$ for start/goal path completion, and $0.33\,\mathrm{s}$ jointly
for smoothing and selection. The last stage generates up to $100$
candidates and selects one feasible reference.

\noindent\textbf{Trajectory Characteristics.}
Larger margins increase clearance and reduce reliance on early passage,
as illustrated in Fig.~\ref{fig:experimental-settings}.
At $\mu=0$, the reference exits the hatched detection region before readiness,
but execution lag creates an additional response opportunity.
Small lateral deviations also create extra contact near
the first detection boundary at $\mu=0$, whereas the $\mu=1$ trajectory leaves
more clearance from this boundary.
These trajectory differences are reflected in the $30$ execution samples per
reference: Nominal attains the lowest individual effectiveness, $1.85$, but also
reaches $4.42$. The larger margins at $\mu=0.7$ and $\mu=1$ reduce mean response
effectiveness from Nominal's $2.64$ to $2.35$ and $2.42$, respectively.
Both settings yield tighter effectiveness distributions, with fewer exceptionally
high values across repeated executions.

\begin{figure}[t!]
  \centering
  \begin{minipage}[t]{0.58\linewidth}
    \vspace{0pt}
    \centering
    \footnotesize
    \textbf{(a) Normalized Effectiveness}\par\vspace{0.6em}
    \includegraphics[width=\linewidth]{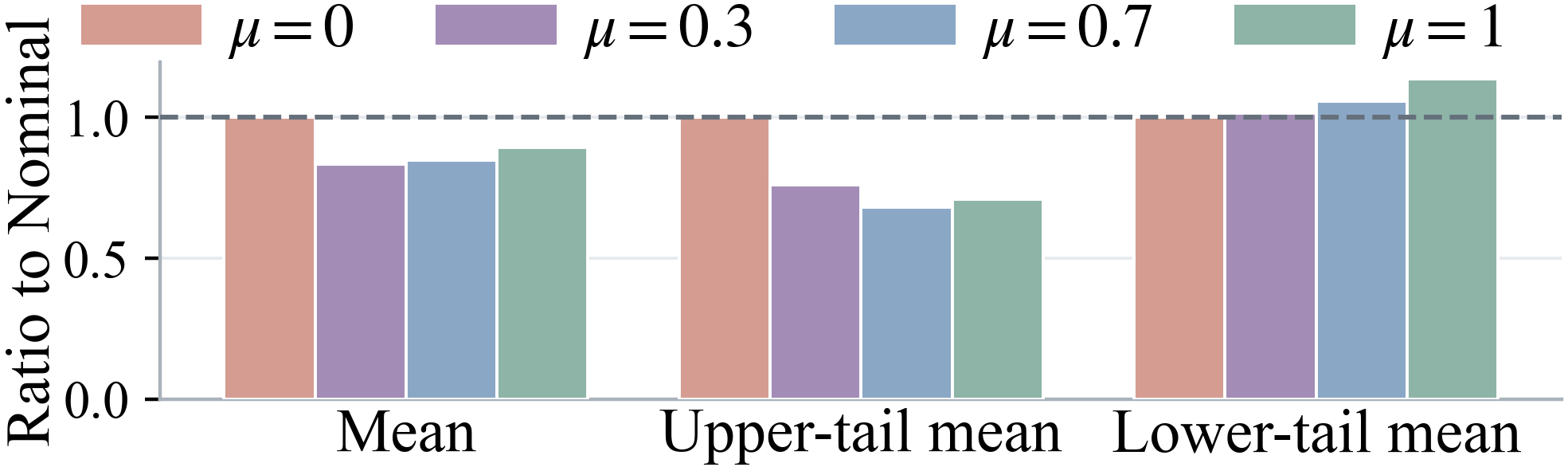}
  \end{minipage}\hfill
  \begin{minipage}[t]{0.4\linewidth}
    \vspace{0pt}
    \centering
    \footnotesize
    \textbf{(b) Paired Comparisons}\par\vspace{0.6em}
    \small
    \renewcommand{\arraystretch}{1.05}
    \setlength{\tabcolsep}{4pt}
    \begin{tabular*}{\linewidth}{@{\extracolsep{\fill}}lcc@{}}
      \toprule
      $\mu$
      & \shortstack{Paired win rate\\(\%, N/R)}
      & \shortstack{Winning gap $\uparrow$\\(N/R)} \\
      \midrule
      $0.3$ & $45.13\,/\,54.87$ & $0.1551\,/\,0.6921$ \\
      $0.7$ & $45.71\,/\,54.29$ & $0.1974\,/\,0.7231$ \\
      $1$ & $49.42\,/\,50.58$ & $0.2719\,/\,0.7121$ \\
      \bottomrule
    \end{tabular*}
  \end{minipage}
  \vspace{-0.1in}
  \setlength{\topsep}{0pt}
  \caption{\textbf{(a)} Relative to nominal planning at $\mu=0$, $\mu=0.3$ yields the lowest
overall mean response effectiveness, and $\mu=0.7$ yields the lowest mean in
the worst 20\% of runs.
\textbf{(b)} Under matched disturbances, robust planning wins slightly more often
and by larger margins. N and R denote nominal and robust planning, respectively.
The winning gap is the mean absolute difference in response effectiveness across
pairs in which the corresponding planner achieves the lower value.}
  \label{fig:margin-fraction-performance}
  \vspace{-0.2in}
\end{figure}

\noindent\textbf{Performance Trade-offs.}
Robust planning improves average and upper-tail performance, while
smaller margins preserve the potential for exceptionally low effectiveness.
A margin of $\mu=0.3$ gives the largest mean reduction of $16.49\%$.
For the worst $20\%$ of executions, $\mu=0.7$ gives the largest mean reduction
of $31.83\%$ in Fig.~\ref{fig:margin-fraction-performance}(a).
Percentages are calculated relative to Nominal.
Nominal retains an advantage in the best executions.
The mean of the best $20\%$ of executions is $13.81\%$ higher at $\mu=1$
than under Nominal planning.
Robust's gains when it wins outweigh its losses when Nominal
wins. It attains lower effectiveness in $50.58$--$54.87\%$ of matched pairs,
and its mean absolute advantage in winning pairs is $2.62$--$4.46$ times
Nominal's in Fig.~\ref{fig:margin-fraction-performance}(b).

\noindent\textbf{Effect of Middle Guide Optimization.}
Separating middle guide optimization from connector completion as in
Sec.~\ref{subsec:overall-framework} reduces both runtime and execution effectiveness.
It uses $12$ guide points and $6$ per connector; full guide optimization updates
$24$ points directly. With all other steps unchanged, planning time decreases
from $3.042$ to $2.481\,\mathrm{s}$ and execution effectiveness from $1.5502$ to
$1.4851$.


\subsection{Comparison with Baselines}
\label{subsec:baseline-comparison}

Four baselines are compared:
\textbf{MPOT} from \citealt{le2023accelerating} directly optimizes
trajectory points using Sinkhorn updates and a GP smoothness cost, then
retimes without smoothing.
\textbf{VP-STO} from \citealt{jankowski2023vpsto} optimizes B-spline
via-points using CMA-ES from multiple initializations.
\textbf{MINLP-L} embeds the blue-side response DP as value constraints
following \citealt{bui2026embedded}, then uses
multistart local optimization with fixed contact branches.
\textbf{GBS} uses beam search on an eight-connected grid, retaining response
histories and pruning labels following
\citealt{irnich2005shortest}, then smooths and retimes the paths.
MPOT and VP-STO run on the GPU, while MINLP-L and GBS run
on the CPU.
Hereafter, Nominal and Robust use $\mu_{\texttt{s}}=\mu_{\texttt{t}}=0$
and $0.7$.

\begin{table}[t!]
  \centering
  \vspace{-8pt}
  \setlength{\topsep}{2pt}
  \caption{Comparison with baselines under Nominal and Robust settings.}
  \label{tab:baseline-comparison}
  \begin{minipage}[c]{0.69\linewidth}
  \centering
  \small
  \renewcommand{\arraystretch}{1.05}
  \setlength{\tabcolsep}{3pt}
  \resizebox{\linewidth}{!}{%
  \begin{tabular}{@{}lrrrrrr@{}}
    \toprule
    & \multicolumn{3}{c}{Nominal}
    & \multicolumn{3}{c}{Robust} \\
    \cmidrule(lr){2-4}\cmidrule(lr){5-7}
    Method
    & \makebox[4em][c]{$T$ (s) $\downarrow$}
    & \makebox[4em][c]{$\mathrm{SR}$ (\%) $\uparrow$}
    & \makebox[4em][c]{$\Delta E$ (\%) $\downarrow$}
    & \makebox[4em][c]{$T$ (s) $\downarrow$}
    & \makebox[4em][c]{$\mathrm{SR}$ (\%) $\uparrow$}
    & \makebox[4em][c]{$\Delta E$ (\%) $\downarrow$} \\
    \midrule
    Ours    & \textbf{2.47} & \textbf{100.00} & $\mathbf{+26.70}$
            & \textbf{2.48} & \textbf{100.00} & --- \\
    MPOT    & 9.36  & 92.69 & $+73.27$  & 17.68 & 94.42 & $+77.81$ \\
    VP-STO  & 4.92  & 99.53 & $+48.90$  & 5.53  & 99.82 & $+17.31$ \\
    MINLP-L & 72.90 & 99.80 & $+101.79$ & 88.18 & 97.38 & $+67.80$ \\
    GBS     & 66.97 & 99.40 & $+77.15$  & 91.03 & 99.98 & $+59.61$ \\
    \bottomrule
  \end{tabular}%
  }
  \end{minipage}\hfill
  \begin{minipage}[c]{0.3\linewidth}
    \centering
    \includegraphics[width=\linewidth]{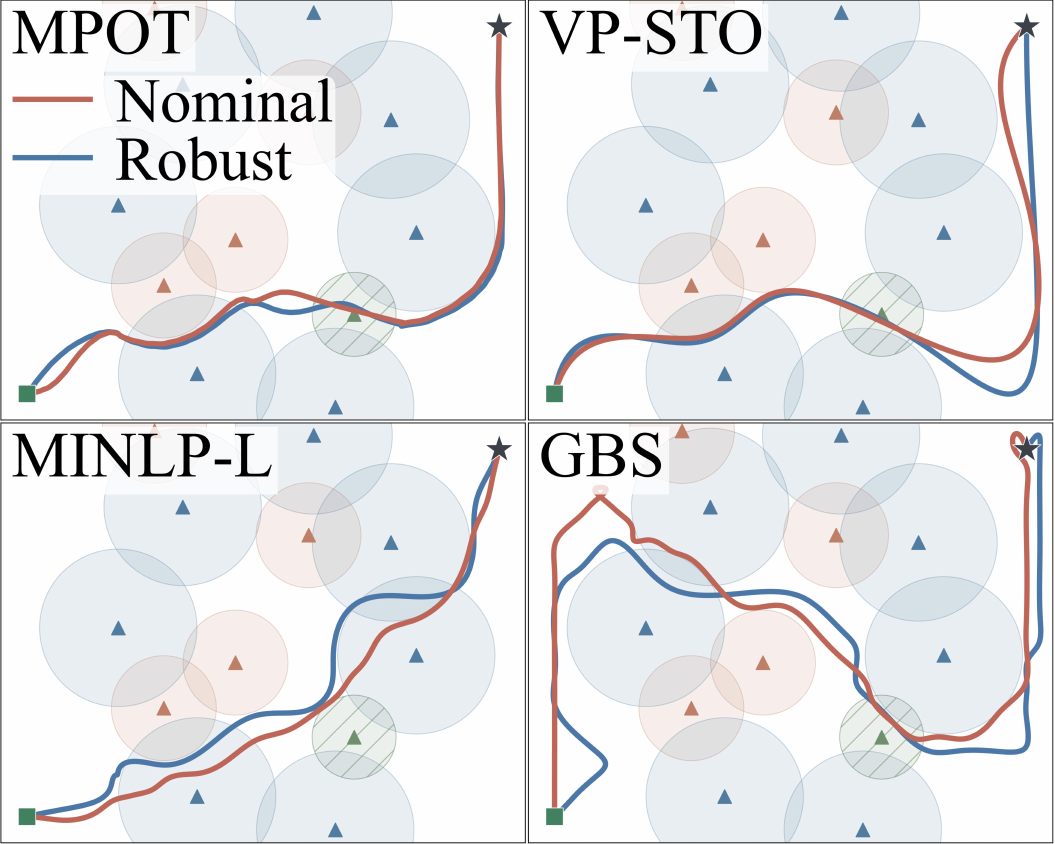}
  \end{minipage}\par
\vspace{-0.2in}
\end{table}


\noindent\textbf{Method Comparison.}
Our method achieves the shortest planning times and lowest response
effectiveness in both settings, as shown in Table~\ref{tab:baseline-comparison}.
Mean planning time $T$ is $2.47\,\mathrm{s}$ for Nominal and $2.48\,\mathrm{s}$
for Robust, $49.80\%$ and $55.15\%$ below those of VP-STO, the fastest baseline.
All $4{,}500$ executions per setting satisfy the constraints and reach the goal
with $\mathrm{SR}=100\%$.
For successful executions, $\Delta E$ averages each environment's percentage
increase in mean effectiveness relative to our Robust setting.
Even the closest Robust baseline, VP-STO, yields $17.31\%$ higher effectiveness.

\noindent\textbf{Benefit of Robustness.}
Robust settings lower mean response effectiveness for Ours and three
of the four baselines.
The mean reduction relative to each method's Nominal setting
is $18.95\%$ for Ours and reaches $19.95\%$ for VP-STO, the largest improvement
among the baselines.
MPOT shows a slight rise in mean effectiveness while its success
rate improves.

\section{Conclusion}
\label{sec:conclusion}

The bi-level planner embeds recovery-constrained response scheduling in a batched
search over sparse trajectory guides. It recomputes optimal schedules over candidate
response times under position deviations and execution delays. In simulation, robust planning
takes 55\% less time than the fastest baseline, and robustness margins reduced mean
response effectiveness in the worst 20\% of runs by up to 32\% relative to nominal
planning. Future work will address multi-robot coordination and online replanning
in dynamic environments.


\newpage

\bibliography{contents/references}

\end{document}